\documentclass[11pt]{article}
\usepackage[margin=1in]{geometry}
\usepackage[T1]{fontenc}
\usepackage{lmodern}
\usepackage{microtype}
\usepackage{authblk}
\usepackage{cite}
\usepackage{amsmath,amssymb,bm}
\usepackage{graphicx}
\usepackage[caption=false]{subfig}
\usepackage[font=small,labelfont=bf]{caption}
\usepackage{booktabs,multirow,array}
\usepackage{algorithm}
\usepackage{algorithmic}
\usepackage{url}
\usepackage{enumitem}
\usepackage{xcolor}
\usepackage[colorlinks=true,linkcolor=blue!50!black,citecolor=blue!50!black,urlcolor=blue!50!black]{hyperref}
\allowdisplaybreaks
\newcommand{\R}{\mathbb{R}}
\newcommand{\E}{\mathbb{E}}
\newcommand{\vc}[1]{\bm{#1}}

\newcommand{\vecop}{\operatorname{vec}}

\title{Metric-Based Few-Shot Learning with\\ Stochastic-Lyapunov Regularization}
\author[1]{Mohammed Ayalew Belay}
\author[2]{Amirshayan Haghipour}
\affil[1]{Simula UiB, Bergen, Norway}
\affil[2]{Norwegian University of Science and Technology (NTNU), Trondheim, Norway}
\date{}

\begin{document}
\maketitle

\begin{abstract}
Prototypical networks classify a query by its distance to class prototypes, the mean embeddings of a few support examples. Because the embedding is updated after every training episode, each prototype traces a trajectory through the embedding space, and we observe that these trajectories wander rather than settle: projected onto their principal components they form long, looping and jagged paths, so the class centers and the decision boundaries between them keep moving throughout training. We explain this behavior by modeling the prototype dynamics as a stochastic differential equation driven by the episodic gradient and by sampling noise, and we show that the episodic loss provides no restoring force along the directions in which prototypes drift. We then introduce two stability-inducing penalties on the prototype trajectory: a velocity term that damps the displacement between consecutive prototypes and a stochastic-Lyapunov term that pulls prototypes toward an exponential moving average of their own history. We show that the regularized recursion admits a Lyapunov function whose expectation is uniformly bounded, and we derive an identity showing that the regularizers attenuate the accumulated gradient impulse by an explicit factor, which shrinks drift linearly and diffusion quadratically in that factor. Trajectory statistics on four benchmarks, namely path length, temporal variance, inter-class spread and drift, confirm that the regularized prototypes are confined and smooth, and a sweep of the regularization weight exposes the trade-off between prototype stability and few-shot accuracy.
\end{abstract}


\section{Introduction}
Few-shot classification learns novel classes from a handful of labeled examples by meta-training on episodes that mimic the test-time task. It is attractive wherever labels are scarce or expensive, as in industrial anomaly detection and fault diagnosis, where faulty operation is rare and seldom annotated~\cite{belay2023survey,belay2026agentic}. Metric-based methods such as Matching Networks~\cite{vinyals2016matching} and Prototypical Networks (ProtoNets)~\cite{snell2017prototypical} learn an embedding $f_\theta$ in which every class is represented by a \emph{prototype}, the mean of its support embeddings, and queries are assigned to the nearest prototype. Since prototypes are recomputed with the current $f_\theta$ in every episode, the prototype of a base class traces a \emph{trajectory} in $\R^d$ over training. Projecting these trajectories onto their leading principal components, as is done for optimization paths~\cite{lorch2016pca,antognini2018pca}, shows that they do not converge (Fig.~\ref{fig:pca}a): prototypes fan out from the origin, loop and cross, and never settle. Moving class centers mean moving Voronoi decision regions, which hampers the formation of consistent class clusters.

We take a dynamical-systems view. Finite-learning-rate stochastic gradient descent is well approximated by an It\^o stochastic differential equation (SDE) whose drift is $-\nabla\mathcal{L}$ and whose diffusion is set by the gradient noise~\cite{li2017sme,mandt2017sgd,li2021validity,fontaine2021sgd,welling2011sgld}. For prototypes this model makes the wandering transparent: the episodic loss is invariant under isometries of the embedding space and decreases when the embedding is inflated, so along these directions the drift vanishes or points outward and the noise accumulates as a random walk~\cite{kunin2021symmetry,oreshkin2018tadam}. We therefore add two forces, in the spirit of stochastic Lyapunov control~\cite{kushner1967}: a \emph{spring} that pulls each prototype toward an exponential moving average (EMA) of its own history (Stochastic-Lyapunov Regularizer, SLR) and a \emph{friction} that penalizes the displacement between consecutive prototypes (Tikhonov Velocity Regularizer, TVR).

Our contributions are:
\begin{enumerate}[label=(\roman*),itemsep=1pt,topsep=2pt]
\item an SDE model of prototype evolution that explains drift through the symmetries of the episodic loss;
\item the SLR/TVR regularizers, which cost two memory vectors per base class;
\item a stability analysis of the regularized recursion, giving a Lyapunov function with uniformly bounded expectation and an identity that quantifies how much drift and diffusion are attenuated;
\item trajectory statistics on MNIST, Fashion-MNIST, SVHN and CIFAR-FS that confirm the predicted behavior, together with the stability--accuracy trade-off. 
\end{enumerate}

\section{Related Work}
\textbf{Metric-based few-shot learning.} Matching Networks~\cite{vinyals2016matching} classify queries by attention over support embeddings, ProtoNets~\cite{snell2017prototypical} by distance to class means, and Relation Networks~\cite{sung2018relation} by a learned similarity; optimization-based methods such as MAML~\cite{finn2017maml} instead learn an initialization that adapts in a few gradient steps. A recurring observation is that prototypes estimated from a few shots are biased and noisy, which has motivated prototype rectification~\cite{liu2020rectification}, an analysis of how the number of shots shapes the learned embedding~\cite{cao2020shots}, and task-dependent metric scaling~\cite{oreshkin2018tadam}. Prototypical networks have also been adapted to industrial few-shot fault diagnosis, including robust prototypical networks for sensor fault diagnosis~\cite{belay2026robust} and Kalman prototypical networks for fault detection in combined-cycle gas turbines~\cite{belay2026kalman}. These works concern how prototypes are formed and used for a task; we study how prototypes \emph{move during meta-training}, and our regularizers only require access to the prototypes during training, so they can be added to such models unchanged.

\textbf{Training dynamics and drift.} Stochastic gradient descent has been modeled by stochastic differential equations~\cite{li2017sme,li2021validity,fontaine2021sgd}, interpreted as approximate Bayesian inference~\cite{mandt2017sgd,welling2011sgld}, and analyzed through the symmetries of the loss, which create conserved or freely diffusing directions in parameter space~\cite{kunin2021symmetry}. Training trajectories are commonly visualized with PCA~\cite{lorch2016pca,antognini2018pca}. In continual learning, abrupt changes of learned representations are a known obstacle~\cite{caccia2022drift}. We apply these tools to the class prototypes themselves and borrow from control theory the notions of stochastic Lyapunov stability~\cite{kushner1967} and input-to-state stability~\cite{jiang2001iss,khalil2002} to design and analyze the regularizers.

\section{Prototype Dynamics}
\subsection{Episodic Training of Prototypical Networks}
Each episode $t$ samples $K$ base classes, a support set $\mathcal{S}_t=\bigcup_k \mathcal{S}_t^k$ with $N$ examples per class and a query set $\mathcal{Q}_t$. With embedding $f_\theta:\mathcal{X}\to\R^d$, the prototype of class $k$ and the class posterior of a query $x$ are
\begin{equation}
\vc{c}_t^k=\frac{1}{N}\sum_{(x,y)\in\mathcal{S}_t^k} f_\theta(x),\qquad
p(y=k\mid x)=\frac{e^{-\|f_\theta(x)-\vc{c}_t^k\|^2}}{\sum_{k'} e^{-\|f_\theta(x)-\vc{c}_t^{k'}\|^2}}.
\label{eq:proto}
\end{equation}
A gradient step on the query negative log-likelihood $\ell_t$, $\theta_{t+1}=\theta_t-\eta\nabla_\theta\ell_t$, moves all prototypes. Stacking the prototypes of all base classes into $\vc{C}_t\in\R^{d\times K}$ (a class absent from episode $t$ keeps its last value), the \emph{prototype trajectory} is the sequence $\{\vc{C}_t\}_{t\ge0}$.

\subsection{Why Prototypes Drift}\label{sec:sde}
Treating the prototypes as the optimization variables, an episode moves them by $\vc{c}_{t+1}=\vc{c}_t-\eta\big(\nabla\ell_t(\vc{c}_t)+\vc{\xi}_t\big)$, where $\vc{\xi}_t$ is the zero-mean noise from class, support, query and mini-batch sampling, with covariance $\vc{\Sigma}$. For small steps this is the Euler discretization of the It\^o SDE~\cite{li2017sme,li2021validity}
\begin{equation}
d\vc{c}_s=-\nabla\mathcal{L}(\vc{c}_s)\,ds+\eta^{1/2}\vc{\Sigma}^{1/2}\,d\vc{W}_s,
\label{eq:sde}
\end{equation}
with $\mathcal{L}$ the expected episodic loss and $\vc{W}_s$ a Wiener process. The SDE has an equilibrium only where $-\nabla\mathcal{L}$ acts as a restoring force, and for ProtoNets it does not. The loss~\eqref{eq:proto} depends on the embeddings only through pairwise distances, so it is invariant under any isometry $z\mapsto\vc{R}z+\vc{b}$ applied to all embeddings at once; $\nabla\mathcal{L}$ therefore has no component along the induced translation and rotation directions, and along them~\eqref{eq:sde} is a pure diffusion whose displacement $\E\|\vc{c}_s-\vc{c}_0\|^2$ grows linearly in $s$. In addition, as long as every query is nearer to its own prototype than to the others, all exponents in the softmax are negative and decrease under the scaling $z\mapsto\gamma z$, $\gamma>1$, so the loss rewards inflating the embedding and the drift has a persistent outward component. This is what Fig.~\ref{fig:pca}a shows: an outward fan superposed on a random walk, which no learning-rate schedule removes. A stabilizing force has to be added.

\section{Stochastic-Lyapunov Regularization}
\subsection{Two Regularizers}
Let $\vc{M}_t=\alpha\vc{M}_{t-1}+(1-\alpha)\vc{C}_t$, $\vc{M}_0=\vc{C}_0$, $0<\alpha<1$, be the EMA of the prototype matrix. We add to the episodic loss a spring toward the EMA and a friction on the prototype velocity,
\begin{equation}
R_{\mathrm{Lyap}}=\tfrac{\mu}{2}\|\vc{C}_t-\vc{M}_{t-1}\|_F^2,\qquad
R_{\mathrm{Tik}}=\tfrac{\lambda}{2}\|\vc{C}_t-\vc{C}_{t-1}\|_F^2,
\label{eq:reg}
\end{equation}
with $\mu,\lambda>0$, and minimize $\mathcal{L}_t(\theta)=\ell_t(\theta)+R_{\mathrm{Lyap}}+R_{\mathrm{Tik}}$ over $\theta$ (Algorithm~\ref{alg}). The memories $\vc{C}_{t-1}$ and $\vc{M}_{t-1}$ are detached, so gradients reach the encoder only through the current prototypes, and the norms are averaged over the $K$ episode classes so that $\lambda$ and $\mu$ are comparable across $K$-way settings. The cost is two $d$-vectors per base class. Intuitively, SLR controls the \emph{position} of a prototype (a Hooke-type spring that shrinks its variance) and TVR controls its \emph{rate of change} (a damping that suppresses oscillation).

\begin{algorithm}[t]
\caption{Episodic training with SLR and TVR}\label{alg}
\begin{algorithmic}[1]
\REQUIRE base classes $\mathcal{D}$, $K$-way $N$-shot, rate $\eta$, weights $\lambda,\mu$, decay $\alpha$
\STATE initialize $\theta$; memories $\vc{C},\vc{M}\leftarrow\emptyset$
\FOR{episode $t=1,\dots,T$}
  \STATE sample classes $\mathcal{V}_t$, support $\mathcal{S}_t$ and query $\mathcal{Q}_t$
  \STATE $\vc{c}_t^k\leftarrow\frac1N\sum_{x\in\mathcal{S}_t^k}f_\theta(x)$ for $k\in\mathcal{V}_t$; $\ell_t\leftarrow$ query NLL~\eqref{eq:proto}
  \STATE $\mathcal{L}_t\leftarrow\ell_t+\frac{\lambda}{2}\|\vc{C}_t-\vc{C}_{t-1}\|_F^2+\frac{\mu}{2}\|\vc{C}_t-\vc{M}_{t-1}\|_F^2$ over $k\in\mathcal{V}_t$ \quad (memories detached; a class seen for the first time contributes $0$)
  \STATE $\theta\leftarrow\theta-\eta\nabla_\theta\mathcal{L}_t$
  \STATE $\vc{M}_t^k\leftarrow\alpha\vc{M}_{t-1}^k+(1-\alpha)\vc{c}_t^k$;\; $\vc{C}_t^k\leftarrow\vc{c}_t^k$ for $k\in\mathcal{V}_t$
\ENDFOR
\end{algorithmic}
\end{algorithm}

\subsection{Why the Regularizers Stabilize the Trajectory}\label{sec:theory}
We analyze the idealized recursion in which the prototypes themselves are updated by gradient descent. Write $\vc{x}_t=\vecop(\vc{C}_t)$, $\vc{m}_t=\vecop(\vc{M}_t)$, and let
\begin{equation}
\vc{v}_t=\vc{x}_t-\vc{x}_{t-1},\qquad \vc{e}_t=\vc{x}_t-\vc{m}_{t-1}
\end{equation}
be the \emph{velocity} of the prototypes and their \emph{deviation} from the running average (with $\vc{x}_{-1}=\vc{m}_{-1}=\vc{x}_0$). With the stochastic episodic gradient $\vc{g}_t$, one step of Algorithm~\ref{alg} is
\begin{equation}
\vc{x}_{t+1}=\vc{x}_t-\eta\big(\vc{g}_t+\lambda\vc{v}_t+\mu\vc{e}_t\big),\qquad
\vc{m}_t=\alpha\vc{m}_{t-1}+(1-\alpha)\vc{x}_t ,
\label{eq:rec}
\end{equation}
i.e.\ the gradient step is corrected by a friction force $-\eta\lambda\vc{v}_t$ and a spring force $-\eta\mu\vc{e}_t$. The natural measure of ``how unsettled'' the prototypes are is the energy
\begin{equation}
V_t=\tfrac12\|\vc{v}_t\|^2+\tfrac12\|\vc{e}_t\|^2 ,
\label{eq:V}
\end{equation}
which is zero exactly when the prototypes are at rest on their running average, and which is, up to the weights, the sum of the two regularizers. Two facts follow from~\eqref{eq:rec}.

\textbf{The energy stays bounded.} Because $\vc{e}_{t+1}=\vc{v}_{t+1}+\alpha\vc{e}_t$, the pair $(\vc{v}_t,\vc{e}_t)$ obeys a linear recursion driven by the gradient,
\begin{equation}
\begin{bmatrix}\vc{v}_{t+1}\\ \vc{e}_{t+1}\end{bmatrix}
=\bigl(\vc{A}\otimes\vc{I}\bigr)
\begin{bmatrix}\vc{v}_{t}\\ \vc{e}_{t}\end{bmatrix}
-\eta\begin{bmatrix}\vc{g}_t\\ \vc{g}_t\end{bmatrix},\qquad
\vc{A}=\begin{bmatrix}-\eta\lambda & -\eta\mu\\ -\eta\lambda & \alpha-\eta\mu\end{bmatrix}.
\label{eq:ss}
\end{equation}
Since $\|\vc{A}\otimes\vc{I}\|_2=\|\vc{A}\|_2$, \eqref{eq:ss} gives $\|(\vc{v}_{t+1};\vc{e}_{t+1})\|\le\|\vc{A}\|_2\|(\vc{v}_t;\vc{e}_t)\|+\sqrt2\,\eta\|\vc{g}_t\|$. If the step is small enough that $\rho_A=\|\vc{A}\|_2<1$ (it suffices that $2\eta^2\lambda^2+\eta^2\mu^2+(\alpha-\eta\mu)^2<1$) and the gradient has bounded second moment $\E\|\vc{g}_t\|^2\le G^2$, then squaring with Young's inequality $(a+b)^2\le(1+\epsilon)a^2+(1+\epsilon^{-1})b^2$ and taking expectations gives, for any $\epsilon>0$ with $\rho=(1+\epsilon)\rho_A^2<1$,
\begin{equation}
\E[V_{t+1}]\le\rho\,\E[V_t]+(1+\epsilon^{-1})\,\eta^2G^2 ,
\label{eq:iss}
\end{equation}
so $\E[V_t]$ never exceeds $(1+\epsilon^{-1})\eta^2G^2/(1-\rho)$ plus a geometrically decaying transient: velocity and deviation are $O(\eta)$ in mean square, uniformly in $t$, and vanish when $\eta_t\to0$. This is an input-to-state stability property~\cite{jiang2001iss,khalil2002}: the energy decreases whenever it exceeds the level set by the gradient forcing. The step condition matters in practice; when $\eta\lambda$ approaches one the friction over-corrects and produces period-two oscillation.

\textbf{Drift and diffusion are attenuated by an explicit factor.} Let
\begin{equation}
\kappa=\frac{1-\alpha}{(1-\alpha)(1+\eta\lambda)+\eta\mu}\in(0,1] .
\label{eq:kappa}
\end{equation}
The combination $\vc{w}_t=\vc{x}_t+\frac{\eta\mu}{1-\alpha}\vc{m}_{t-1}$ evolves as $\vc{w}_{t+1}=\vc{w}_t-\eta\vc{g}_t-\eta\lambda\vc{v}_t$, because $\vc{m}_t-\vc{m}_{t-1}=(1-\alpha)\vc{e}_t$ cancels the spring term. Summing over $t<T$ and eliminating $\vc{w}$ with $\vc{m}_{T-1}=\vc{x}_T-\vc{e}_T$ gives the exact identity
\begin{equation}
\vc{x}_T-\vc{x}_0=-\kappa\,\eta\sum_{t=0}^{T-1}\vc{g}_t+\vc{r}_T ,
\label{eq:ident}
\end{equation}
where the remainder $\vc{r}_T=\big(\eta\mu\,\vc{e}_T+(1-\alpha)\eta\lambda\,\vc{v}_T\big)\kappa/(1-\alpha)$ is bounded by~\eqref{eq:iss}. Without regularization $\kappa=1$ and $\vc{r}_T=0$. Hence a persistent gradient component produces $\kappa$ times the drift it would produce in a ProtoNet, and along the flat directions of Sec.~\ref{sec:sde}, where $\vc{g}_t$ is zero-mean noise, the diffusion $\E\|\vc{x}_T-\vc{x}_0\|^2$ grows $\kappa^2$ times as fast. The spring enters $\kappa$ through $\eta\mu$ and is the term that supplies the restoring force; the friction enters only through $1+\eta\lambda$ and mainly smooths the path.

Three predictions guide the experiments.
\begin{enumerate}[label=(\alph*),itemsep=1pt,topsep=2pt]
\item \emph{Velocity versus displacement:} the per-step velocity in~\eqref{eq:ss} keeps the full $O(\eta)$ noise term, so the mean squared displacement per episode is not necessarily reduced; what the regularizers remove is the \emph{accumulation} of displacements, so path length, variance and drift should fall while per-step velocity need not.
\item \emph{Encoder:} Algorithm~\ref{alg} updates $\theta$, not the prototypes; linearizing $\vc{C}_{t+1}\approx\vc{C}_t+\vc{J}_t(\theta_{t+1}-\theta_t)$ with $\vc{J}_t=\partial\vc{C}/\partial\theta$ replaces $\eta$ by $\eta\vc{J}_t\vc{J}_t^{\!\top}$, so the analysis holds per eigendirection with an effective step $\eta s_i$ and $\kappa$ can be much smaller than its nominal value.
\item \emph{Trade-off:} the spring also attenuates the \emph{useful} drift that moves prototypes apart, so large $\mu$ must be expected to cost accuracy.
\end{enumerate}
A direct simulation of~\eqref{eq:rec} with white-noise gradients confirms~\eqref{eq:iss}--\eqref{eq:ident}: with $\eta=0.1$, $\lambda=\mu=2$, $\alpha=0.9$ the measured drift and diffusion ratios are $0.314$ and $0.099$ against the predicted $\kappa=0.313$ and $\kappa^2=0.098$.

\section{Experiments}\label{sec:exp}
\subsection{Setup}
\textbf{Datasets.} MNIST~\cite{lecun1998mnist}, Fashion-MNIST~\cite{xiao2017fmnist} (both 28$\times$28) and SVHN~\cite{netzer2011svhn} (cropped digits, 32$\times$32, colour) have ten classes each, of which classes 0--6 are used for meta-training and 7--9 are held out; CIFAR-FS~\cite{bertinetto2019r2d2} uses the standard 64/16/20 split of CIFAR-100 (32$\times$32).

\textbf{Model and protocol.} ProtoNet and SPN share a Conv-4 backbone (four blocks of 64 filters, batch normalization, ReLU, 2$\times$2 max-pooling)~\cite{chen2019closer}, trained on 5-way 5-shot episodes with 15 queries per class using Adam~\cite{kingma2015adam} at $10^{-3}$, halved every 2000 episodes. Test episodes are 5-way on CIFAR-FS and 3-way on the ten-class datasets (three novel classes); accuracy is the mean over 1000 test episodes with its 95\% confidence interval. Unless stated otherwise SPN uses $\lambda=\mu=1$, $\alpha=0.9$, and all numbers are means over three seeds.

\begin{figure}[t]
\centering
\subfloat[ProtoNet]{\includegraphics[width=0.44\textwidth]{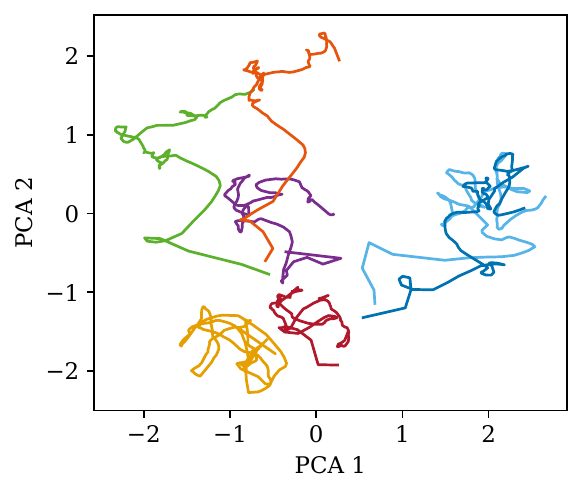}}\hspace{0.04\textwidth}
\subfloat[SPN (ours)]{\includegraphics[width=0.44\textwidth]{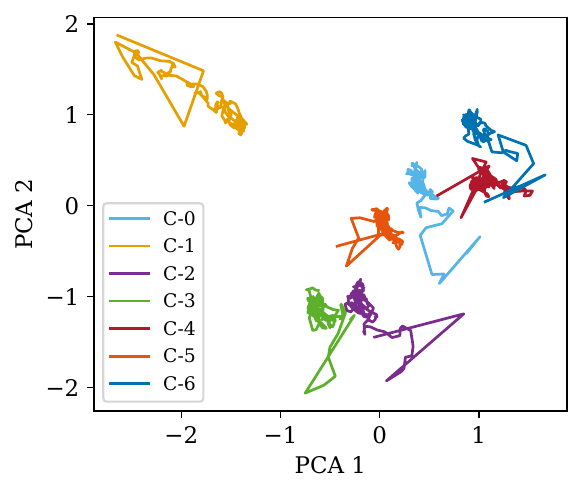}}
\caption{PCA projection of seven class-prototype trajectories over 200 training episodes on MNIST (5-way 5-shot). (a)~ProtoNet prototypes fan out from the origin and wander. (b)~With SLR+TVR they move to a fixed configuration and stay there.}
\label{fig:pca}
\end{figure}

\textbf{Trajectories.} Prototypes of seven base classes are recorded on a fixed probe support set of ten images per class, which isolates parameter-induced motion from support-sampling noise, after every episode for 200 episodes on MNIST (Fig.~\ref{fig:pca}) and after every tenth of 20\,000 episodes otherwise.

\textbf{Trajectory metrics.} For tracked prototypes $\vc{c}_t^{(k)}$, $k=1,\dots,K$, $t=0,\dots,T$, with time average $\bar{\vc{c}}^{(k)}=\frac{1}{T+1}\sum_t\vc{c}_t^{(k)}$, we report:
\begin{enumerate}[itemsep=1pt,topsep=2pt]
\item \emph{Prototype velocity} (per-step jitter), the mean squared displacement per episode,
\begin{equation}
\mathrm{MSD}=\frac{1}{TK}\sum_{t=1}^{T}\sum_{k}\big\|\vc{c}_t^{(k)}-\vc{c}_{t-1}^{(k)}\big\|^2 ; \label{eq:msd}
\end{equation}
\item \emph{Path length} (accumulated displacement), the total variation of each trajectory,
\begin{equation}
\mathrm{TV}=\frac{1}{K}\sum_{k}\sum_{t=1}^{T}\big\|\vc{c}_t^{(k)}-\vc{c}_{t-1}^{(k)}\big\| ; \label{eq:tv}
\end{equation}
\item \emph{Temporal variance} (dispersion), how far a prototype strays from its average position,
\begin{equation}
\mathrm{Var}=\frac{1}{(T+1)K}\sum_{t=0}^{T}\sum_{k}\big\|\vc{c}_t^{(k)}-\bar{\vc{c}}^{(k)}\big\|^2 ; \label{eq:var}
\end{equation}
\item \emph{Spread} (inter-class separation), the mean pairwise distance between class trajectories, which should stay large while the other quantities shrink,
\begin{equation}
\mathrm{Spread}=\frac{2}{K(K-1)(T+1)}\sum_{i<j}\sum_{t=0}^{T}\big\|\vc{c}_t^{(i)}-\vc{c}_t^{(j)}\big\|^2 ; \label{eq:spread}
\end{equation}
\item \emph{Drift} (long-term displacement), the distance between the final and initial prototype,
\begin{equation}
\mathrm{Drift}=\frac{1}{K}\sum_{k}\big\|\vc{c}_T^{(k)}-\vc{c}_0^{(k)}\big\| . \label{eq:drift}
\end{equation}
\end{enumerate}

\begin{figure}[t]
\centering
\includegraphics[width=0.85\textwidth]{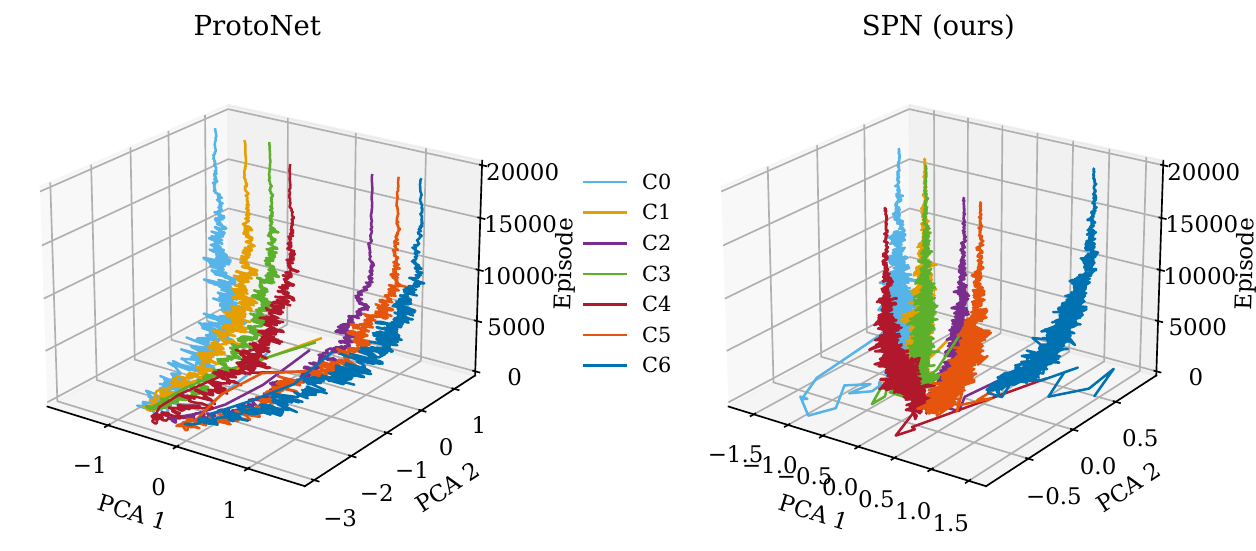}
\caption{Trajectories on CIFAR-FS unrolled in time (PCA-1, PCA-2, episode; 20\,000 episodes). Left: ProtoNet prototypes keep spreading outward. Right: SPN prototypes settle within the first few thousand episodes.}
\label{fig:3d}
\end{figure}

\begin{table}[t]
\centering
\caption{Prototype-trajectory statistics of Prototypical Networks (PN) and the regularized model (SPN, $\lambda=\mu=1$), 5-way 5-shot, seven tracked base classes, mean over three seeds. Lower is more stable for all rows but the spread.}
\label{tab:traj}
\small
\begin{tabular}{lcccccccc}
\toprule
\multirow{2}{*}{Metric} & \multicolumn{2}{c}{MNIST} & \multicolumn{2}{c}{F-MNIST} & \multicolumn{2}{c}{SVHN} & \multicolumn{2}{c}{CIFAR-FS} \\
 & PN & SPN & PN & SPN & PN & SPN & PN & SPN \\
\midrule
Velocity (MSD) $\downarrow$ & 0.07 & 0.10 & 0.07 & 0.02 & 0.06 & 0.04 & 0.09 & 0.06 \\
Path length $\downarrow$ & 27.53 & 26.81 & 294.60 & 147.29 & 241.89 & 168.96 & 287.26 & 235.85 \\
Variance $\downarrow$ & 2.02 & 0.32 & 0.86 & 0.19 & 1.18 & 0.39 & 1.25 & 0.16 \\
Spread & 14.23 & 6.73 & 16.38 & 7.08 & 10.54 & 4.82 & 5.79 & 1.93 \\
Drift $\downarrow$ & 4.99 & 2.30 & 5.52 & 2.99 & 10.04 & 7.00 & 9.46 & 5.50 \\
\bottomrule
\end{tabular}

\end{table}

\subsection{Prototype Stability}
Figures~\ref{fig:pca} and~\ref{fig:3d} show the effect qualitatively; Table~\ref{tab:traj} quantifies it. On all four datasets the regularizers reduce the temporal variance by a factor of three to eight (e.g.\ $1.25\to0.16$ on CIFAR-FS, $2.02\to0.32$ on MNIST), the drift by 30--55\%, and the path length by up to a half, and they do so consistently across grayscale, colour and natural-image data. The spread also shrinks by a factor of two to three: this is the removal of the scale inflation predicted in Sec.~\ref{sec:sde}, not a collapse of the classes, as Fig.~\ref{fig:pca}b and Fig.~\ref{fig:rad} show; the mean prototype norm of a ProtoNet keeps growing during training whereas under SPN it stays constant. Prediction (a) is also borne out: the per-episode velocity (MSD row) is of the same order for both models and on MNIST is even slightly larger under SPN, while every accumulated quantity falls. The regularizers do not slow the prototypes down; they stop their steps from adding up.

\subsection{Ablation and the Stability--Accuracy Trade-off}
\begin{figure}[t]
\centering
\subfloat[prototype norm]{\includegraphics[width=0.44\textwidth]{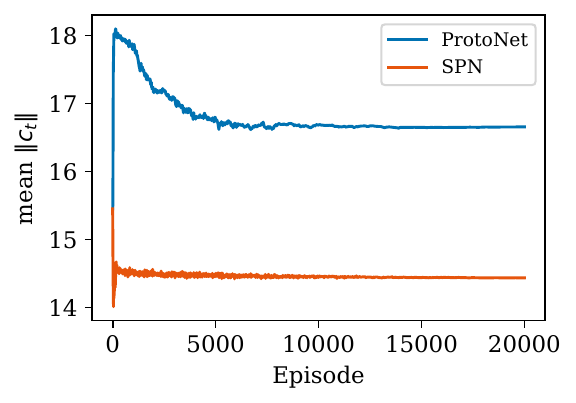}}\hspace{0.04\textwidth}
\subfloat[sweep of $\lambda=\mu$]{\includegraphics[width=0.44\textwidth]{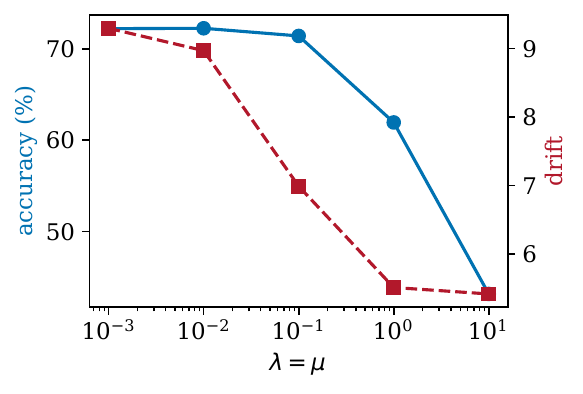}}
\caption{CIFAR-FS. (a)~Mean norm of the tracked prototypes during training: the ProtoNet embedding inflates, the SPN embedding does not. (b)~Accuracy and drift as a function of the regularization weight ($\lambda=\mu=0$ plotted at $10^{-3}$).}
\label{fig:rad}
\end{figure}

Table~\ref{tab:abl} separates the two terms on CIFAR-FS and compares them with gradient-norm clipping, the simplest fix for erratic updates, and then varies $\lambda=\mu$. The results match the analysis of Sec.~\ref{sec:theory}. Clipping shortens the path but leaves variance and drift essentially unchanged, because it adds no restoring force. SLR alone gives the largest reduction in variance and drift (it is the term that enters $\kappa$ through $\eta\mu$), TVR alone mainly shortens the path, and the combination is the most stable. Stability, however, is bought with accuracy, as prediction (c) anticipates: at $\lambda=\mu=0.1$ the variance drops by $3.6\times$ and the drift by a quarter for an accuracy loss of under one point, at $\lambda=\mu=1$ the variance drops by $8\times$ for ten points, and at $\lambda=\mu=10$ the spring dominates the task gradient and accuracy collapses. The regularization weight therefore sets an operating point on a stability--accuracy curve (Fig.~\ref{fig:rad}b), and a weight around $0.1$ with the present learning rate retains the accuracy of the baseline while removing most of the prototype motion.

\begin{table}[t]
\centering
\caption{Ablation on CIFAR-FS (5-way 5-shot, three seeds): trajectory statistics and accuracy for each regularizer alone, both, gradient clipping, and a sweep of the regularization weight.}
\label{tab:abl}
\small
\begin{tabular}{lcccc}
\toprule
Variant & Path len. & Var. & Drift & Acc. (\%) \\
\midrule
ProtoNet ($\lambda=\mu=0$) & 287.76 & 1.29 & 9.29 & 72.2$\pm$0.6 \\
ProtoNet + grad.\ clipping & 246.15 & 1.04 & 8.92 & 72.4$\pm$0.6 \\
TVR only ($\lambda=1$) & 248.08 & 0.32 & 6.99 & 68.0$\pm$0.6 \\
SLR only ($\mu=1$) & 296.16 & 0.20 & 5.58 & 68.5$\pm$0.6 \\
TVR + SLR ($\lambda=\mu=1$) & 235.05 & 0.16 & 5.52 & 62.0$\pm$0.6 \\
\midrule
TVR + SLR, $\lambda=\mu=0.01$ & 284.09 & 0.80 & 8.97 & 72.3$\pm$0.6 \\
TVR + SLR, $\lambda=\mu=0.1$ & 285.20 & 0.36 & 6.99 & 71.4$\pm$0.6 \\
TVR + SLR, $\lambda=\mu=10$ & 94.58 & 0.08 & 5.42 & 43.2$\pm$0.6 \\
\bottomrule
\end{tabular}

\end{table}

\section{Conclusion}
Prototype trajectories in prototypical networks wander because the episodic loss is blind to isometries of the embedding and rewards its inflation, so the stochastic gradient noise accumulates as a random walk. Two cheap penalties, a spring toward the running prototype average and a friction on the prototype velocity, turn the recursion into an input-to-state stable system with a bounded Lyapunov energy and attenuate the accumulated gradient impulse by an explicit factor $\kappa$. On four benchmarks the regularized prototypes are confined and smooth, with the per-step velocity unchanged and every accumulated quantity reduced, exactly as the analysis predicts; the same spring also damps the useful motion that separates classes, so the regularization weight trades prototype stability against accuracy. Learning-rate-aware or annealed weights, which would keep the stabilizing force without its late-training cost, the combination of the regularizers with prototypical models for industrial fault diagnosis~\cite{belay2026robust,belay2026kalman}, and the use of the same control-theoretic view in continual few-shot learning, where representation drift is the central obstacle, are natural next steps.

\bibliographystyle{IEEEtran}
\bibliography{refs}

\end{document}